\documentclass[10pt,letterpaper,twocolumn]{article}
\usepackage[letterpaper,margin=0.75in,top=0.78in,bottom=0.85in,footskip=26pt]{geometry}
\usepackage[T1]{fontenc}
\usepackage{newtxtext}
\usepackage{amsmath,newtxmath}
\usepackage{microtype}
\usepackage{graphicx,booktabs,multirow,array}
\usepackage[font=small,labelfont=bf,labelsep=period,skip=5pt]{caption}
\usepackage{enumitem}
\usepackage{titlesec}
\usepackage{placeins}
\usepackage[round,authoryear]{natbib}
\setcitestyle{aysep={}}
\usepackage[hyphens]{url}
\usepackage{xcolor}
\definecolor{linkblue}{HTML}{1F4C72}
\usepackage[unicode,colorlinks=true,allcolors=linkblue,bookmarksnumbered=true]{hyperref}
\usepackage{bookmark}
\hypersetup{
  pdftitle={Towards Faithful Benchmarking for On-the-Fly Category Discovery: Semantic Preservation, Online Dynamics and Temporal Auditability},
  pdfauthor={Bohan Zhang, Ceteng Fu, Weidong Tang, Zhixiang Chi, Yang Wang, Yanan Wu}
}
\AtBeginDocument{\let\cite\citep}
\titleformat{\section}{\large\bfseries}{\thesection}{0.6em}{}
\titleformat{\subsection}{\normalsize\bfseries\raggedright\hyphenpenalty=10000}{\thesubsection}{0.6em}{}
\titlespacing*{\section}{0pt}{12pt plus 2pt minus 2pt}{5pt}
\titlespacing*{\subsection}{0pt}{10pt plus 2pt minus 2pt}{4pt}
\titlespacing*{\paragraph}{0pt}{6pt plus 1pt minus 1pt}{0.5em}
\setlist[itemize]{leftmargin=1.3em,itemsep=2pt,topsep=4pt,parsep=0pt}
\makeatletter
\newcommand{\affiliations}[1]{\gdef\@affiliations{#1}}
\newcommand{\equalcontrib}{\textsuperscript{,*}}
\newcommand{\corresponding}{\textsuperscript{,\textdagger}}
\renewcommand{\maketitle}{%
  \begingroup
  \centering
  {\fontsize{16}{18.5}\selectfont\bfseries\@title\par}
  \vspace{9pt}
  {\fontsize{11.5}{14}\selectfont\@author\par}
  \vspace{5pt}
  {\small\@affiliations\par}
  \vspace{3pt}
  {\small\textsuperscript{*}These authors contributed equally.\qquad
          \textsuperscript{\textdagger}Corresponding author.\par}
  \endgroup}
\makeatother
\renewenvironment{abstract}{%
  \par\vspace{10pt}\hrule\vspace{7pt}
  \noindent\textbf{Abstract.}\enspace\ignorespaces
}{\par}
\newenvironment{links}{\par\vspace{5pt}\centering}{\par\vspace{7pt}\hrule\vspace{10pt}}
\newcommand{\link}[2]{\textbf{#1}\enspace\textemdash\enspace\url{#2}}

\title{Towards Faithful Benchmarking for On-the-Fly Category Discovery:\\Semantic Preservation, Online Dynamics and Temporal Auditability}
\author{
    Bohan Zhang\textsuperscript{\rm 1}\equalcontrib,
    Ceteng Fu\textsuperscript{\rm 1}\equalcontrib,
    Weidong Tang\textsuperscript{\rm 1},
    Zhixiang Chi\textsuperscript{\rm 2},
    Yang Wang\textsuperscript{\rm 3},
    Yanan Wu\textsuperscript{\rm 1}\corresponding
}
\affiliations{
    \textsuperscript{\rm 1}College of Information and Electrical Engineering, China Agricultural University, Beijing, China\\
    \textsuperscript{\rm 2}Department of Electrical and Computer Engineering, University of Toronto, Toronto, Canada\\
    \textsuperscript{\rm 3}Department of Computer Science and Software Engineering, Concordia University, Montreal, Canada\\
    zbohan082@gmail.com, fceteng@163.com, wdtang29@gmail.com,\\
    zhxchi@ece.utoronto.ca, yang.wang@concordia.ca, ynwu@cau.edu.cn
}

\date{}
\begin{document}
\twocolumn[{\begin{@twocolumnfalse}

\maketitle

\begin{abstract}
On-the-Fly Category Discovery (OCD) requires models to recognize known classes while discovering novel categories from a continuously arriving test stream. However, existing protocols largely inherit Hungarian-style evaluation from NCD and GCD, treating pre-established known-class outputs and newly created novel clusters as equally permutation-invariant. Such post-hoc relabeling can reinterpret committed known-class decisions, weaken penalties for known--novel routing errors, and conceal failures at the discovery boundary. Moreover, endpoint-only scores overlook the sequential nature of OCD. We therefore propose an \textit{AAUC-based} online evaluation protocol that preserves known-class output identities, restricts Hungarian matching to anonymous novel clusters, penalizes missed and false discoveries through union-based evaluation, and measures performance throughout the stream using \textit{AAUC-H}. A paired re-evaluation of six representative methods on seven benchmarks substantially changes their rankings and exposes boundary collapse, category fragmentation, excessive merging, and online degradation overlooked by conventional metrics. To further mitigate concerns about test-category overlap with vision--language pretraining data, we construct \textit{BYD-NEV-OCD-2023}, a fine-grained dataset comprising vehicle categories introduced after the release of widely used pretrained backbones and curated through automated filtering, deduplication, and multi-round manual verification. Together, our protocol and benchmark provide a more faithful and reliable foundation for evaluating OCD.
\end{abstract}
\begin{links}
    \link{Code}{https://github.com/brandinzhang/OCD-Bench}
\end{links}
\end{@twocolumnfalse}}]

\section{Introduction}

Over the past decade, deep learning has driven remarkable progress in closed-world visual recognition~\cite{dosovitskiy2020image,he2016deep,huang2017densely,wu2021gm,krizhevsky2012imagenet}. However, deployed models inevitably encounter categories that were unseen during training~\cite{bendale2015opensetdeepnetworks,Bendale_2015,hendrycks2018baselinedetectingmisclassifiedoutofdistribution,6365193,boult2019learning,wu2023metazscil,Joseph_2021_CVPR}. Novel Class Discovery (NCD) addresses this challenge by transferring knowledge from labeled known classes to cluster unlabeled samples drawn exclusively from novel categories~\cite{NCD}. Generalized Category Discovery (GCD) further allows known and novel classes to coexist in the unlabeled data, requiring models to recognize known classes while discovering novel ones~\cite{vaze2022generalizedcategorydiscovery}.

\begin{figure*}[t]
\centering
\includegraphics[width=\linewidth]{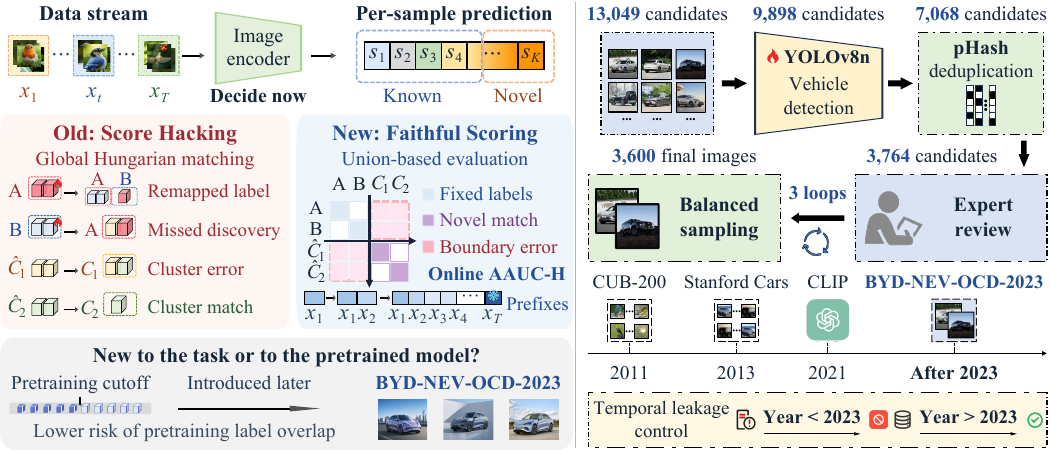}
\caption{(Left) Global Hungarian matching can hide errors. From top to bottom, the four rows show a remapped known label, a novel sample assigned to a known class, a mismatched novel cluster, and a correctly matched one. We keep known labels fixed, match only novel clusters, and track \textit{AAUC-H} across stream prefixes. (Right) For \textit{BYD-NEV-OCD-2023}, we combine automated filtering with expert review and select post-2023 vehicle models to limit potential overlap with pretraining labels.}
\label{fig:teaser}
\label{fig:byd-dataset}
\end{figure*}

Nevertheless, NCD and GCD typically assume access to a static unlabeled dataset and perform discovery offline. On-the-Fly Category Discovery (OCD) extends this setting to an online stream, where samples arrive continuously~\cite{aggarwal2003framework,Cao2006DensityBasedCO}. For each incoming sample, the model must immediately assign it to a known or previously discovered category, or instantiate a new category, without accessing future samples~\cite{SMILE}. Recent studies have explored multi-prototype hashing~\cite{PHE}, diffusion-based augmentation~\cite{DiffGRE}, language-assisted representations~\cite{SynC}, adaptive distribution modeling~\cite{AGE}, assignment-driven learning~\cite{ADHL,DPBOA}, hash-free discovery~\cite{LTC}, and test-time adaptation~\cite{TALON}.

Despite this progress, OCD evaluation largely inherits Hungarian-style clustering accuracy from NCD and GCD, leading to three mismatches. \textbf{(L1) Output-identity mismatch.} Hungarian matching treats all predicted identifiers as permutation-invariant and selects a post-hoc mapping that maximizes accuracy~\cite{hubert1985comparing,strehl2002cluster,kuhn1955hungarian}. While appropriate for anonymous novel clusters as in GCD or NCD~\cite{JMLR:v11:vinh10a}, this assumption does not hold for known-class outputs whose correspondence is fixed before inference after offline training in OCD. Global relabeling can therefore reinterpret committed known-class decisions. \textbf{(L2) Known--novel routing mismatch.} Conventional Old and New accuracies are computed only on their respective ground-truth subsets, so novel samples routed to known outputs and known samples routed to novel clusters are not fully reflected. Under Greedy-Hungarian evaluation, the same predicted identifier may even receive different meanings across the two subsets. \textbf{(L3) Temporal evaluation mismatch.} Endpoint-only accuracy reduces OCD to a final clustering result, overlooking discovery timeliness, identity stability, and degradation caused by accumulated online errors.

Figure~\ref{fig:teaser} illustrates our union-based online protocol and temporally controlled benchmark. We keep known-class identities fixed and apply Hungarian matching only to anonymous novel clusters. For each group, known or novel, we evaluate the union of samples that belong to it and those assigned to it. This penalizes both missed discoveries (novel samples assigned to known classes) and false discoveries (known samples assigned to novel clusters). We recompute both scores on every stream prefix and average each score over time. We take the harmonic mean of these averages, \textit{AAUC-H}, as our primary metric so that success on one side cannot mask failure on the other.

We re-evaluate six representative methods on seven benchmarks by applying Strict-Hungarian and our protocol to identical predictions. The two protocols yield substantially different rankings and diagnoses. Our analysis reveals known--novel boundary collapse, category proliferation, excessive merging, and declining performance over time. These findings highlight the need for reliable boundary routing and continual prototype management in OCD.

Beyond the evaluation protocol, benchmark validity is another concern. Category discovery methods increasingly rely on vision--language models such as CLIP~\cite{radford2021learningtransferablevisualmodels}, while established benchmarks may overlap with web-scale pretraining data in categories, visual concepts, or images~\cite{GET,SynC,TLSA,AGCDLLM}. As a result, apparent discovery gains may partly reflect the reactivation of pretrained knowledge rather than the identification of genuinely unseen concepts~\cite{uday2020large,carlini2021extracting,lee2022deduplicating}. To mitigate this issue, we construct \textit{BYD-NEV-OCD-2023}, a temporally auditable fine-grained dataset with $24$ new-energy vehicle categories introduced after the release of widely used pretrained backbones. It contains $3{,}600$ images selected from more than $13{,}000$ candidates through automated filtering, deduplication, and manual verification, providing a more reliable testbed for \mbox{emerging-category discovery}.

In summary, our main contributions are as follows:
\begin{itemize}
\item \textbf{We expose a fundamental evaluation mismatch in OCD.}
We show that Hungarian-style accuracy can reinterpret pre-established known-class outputs, inadequately penalize known--novel boundary errors, obscure category proliferation and merging, and overlook online dynamics.

\item \textbf{We introduce a union-based online evaluation protocol.}
The proposed protocol preserves the pre-established identities of known-class outputs, applies permutation-invariant matching only to novel clusters, and evaluates performance throughout the test stream using \textit{AAUC-H}. A paired re-evaluation of six methods on seven datasets reveals substantial ranking changes and previously overlooked failure modes.

\item \textbf{We construct a temporally controlled OCD benchmark.}
\textit{BYD-NEV-OCD-2023} is built through time-aware category selection and multi-stage human--machine curation, providing a more auditable testbed for discovering emerging categories with reduced risk of direct \mbox{pretraining overlap}.
\end{itemize}
\section{Related Work}

\paragraph{Category Discovery.} \textit{Novel Category Discovery} (NCD) focuses on identifying novel semantic categories beyond the training label space by transferring knowledge from known categories~\cite{NCD,han21autonovel,fini2021unifiedobjectivenovelclass}. Building upon NCD, \textit{Generalized Category Discovery} (GCD) considers a more realistic scenario where known and novel categories coexist in the unlabeled data, requiring simultaneous recognition of known categories and discovery of novel ones~\cite{vaze2022generalizedcategorydiscovery, GCD, wen2023parametricclassificationgeneralizedcategory, Zhang_2025_CVPR, shipard2026omnigcdabstractinggeneralizedcategory,wu2023metagcd}. Recent GCD approaches further explore improved representation learning with techniques such as contrastive learning, vision-language supervision, and multimodal modeling.

Nevertheless, both NCD and GCD typically assume an offline setting, where the complete unlabeled dataset is available during inference. To address the limitation of static category discovery, \textit{On-the-Fly Category Discovery} (OCD) extends the problem to streaming scenarios, where samples arrive sequentially and models are required to discover novel categories while maintaining previously acquired knowledge~\cite{SMILE,PHE,DiffGRE,LTC,TALON,ADHL,tang2026pacoproxytaskalignmentonline,rebuffi2017icarlincrementalclassifierrepresentation,Kirkpatrick_2017,sun2016deepcoralcorrelationalignment}. Recent OCD studies investigate online representation adaptation and dynamic category assignment, shifting category discovery from offline clustering toward continuous discovery in evolving data streams.

\paragraph{Hungarian-style Evaluation Protocol.}
Hungarian matching is widely used to compute clustering accuracy in category discovery benchmarks~\cite{NCD,vaze2022generalizedcategorydiscovery}. Since predicted cluster indices have no fixed correspondence with ground-truth labels, the evaluator aligns clusters with categories according to their sample overlap. The Hungarian algorithm then selects the one-to-one assignment that yields the largest number of correct predictions~\cite{kuhn1955hungarian}, after which clustering accuracy is calculated. This permutation-invariant evaluation is standard in NCD and GCD, where predicted clusters have no predefined semantic identities.

OCD studies generally retain the same evaluation procedure and report All, Old, and New accuracies. Strict-Hungarian learns one assignment jointly over old and novel categories and uses it for all three scores. Greedy-Hungarian partitions the test samples by their ground-truth old or novel status, matches the two subsets independently, and then aggregates their accuracies. The main distinction is therefore whether old and novel samples share a single assignment or use separate assignments.

\section{Rethinking OCD Evaluation}
\label{sec:rethinking}

Existing OCD benchmarks largely inherit evaluation protocols and datasets from offline category discovery. However, OCD differs from NCD and GCD in two essential aspects. Its output space contains both semantically predefined known-class labels and anonymous novel-class clusters, while its predictions are generated sequentially and must take effect immediately. Moreover, the increasing use of large-scale pretrained models raises concerns about whether established benchmarks truly represent unseen categories.
We rethink OCD evaluation from both metric and benchmark perspectives. We first identify three mismatches in existing Hungarian-style evaluation and introduce a union-based online protocol that preserves known-class identities, explicitly penalizes known–novel routing errors, and evaluates performance throughout the stream. We further construct a temporally auditable benchmark to reduce the risk of direct overlap with pretraining data.

\subsection{Limitations of Existing Evaluation Protocols}
\label{sec:limitations}

Existing OCD methods typically inherit Hungarian-style clustering accuracy from NCD and GCD. Given predicted identifiers $\hat y_i$ and ground-truth labels $y_i$, Hungarian matching searches for an optimal one-to-one mapping:
{\small
\begin{equation}
\pi^*=\arg\max_{\pi}\sum_i\mathbf{1}[\pi(\hat y_i)=y_i]
\end{equation}
}
This permutation-invariant evaluation is appropriate when all predicted outputs are anonymous clusters. OCD, however, produces a heterogeneous output space: known-class outputs have fixed semantic identities established during training, whereas novel-class outputs remain anonymous. Applying Hungarian matching uniformly to both output types introduces three fundamental mismatches.

\paragraph{Output-Identity Mismatch.} A known-class prediction is an immediate semantic decision whose identity is fixed before online inference. Existing protocols nevertheless include known-class outputs in the Hungarian assignment, allowing their meanings to be changed after the complete test stream has been observed. Consequently, an incorrect known-class prediction may be partially corrected through post-hoc relabeling, and the resulting score may not faithfully reflect the model’s original semantic decisions.

The problem is more pronounced under Greedy-Hungarian evaluation, which independently estimates mappings on the ground-truth known- and novel-class subsets. The same predicted identifier may therefore receive different meanings in two evaluations, making the reported scores inconsistent with any unique interpretation of \mbox{the model’s output}.

\paragraph{Known–Novel Routing Mismatch.} For each test sample, an OCD model must decide whether it belongs to a known category or should trigger novel-class discovery. However, conventional known- and novel-class accuracies are computed only on their respective ground-truth subsets, so errors across the known–novel boundary are not fully captured.

For example, a novel sample assigned to a known-class output may be remapped to a novel category during Hungarian evaluation, while a known sample assigned to a novel cluster may be remapped in the opposite direction. Such errors reflect a failure to decide whether a sample should be recognized as known or handled as novel, rather than a simple confusion between categories. Greedy-Hungarian may conceal them through subset-specific mappings, whereas Strict-Hungarian still allows global reassignment across the two output spaces. Neither protocol directly evaluates known–novel routing.

\paragraph{Temporal Evaluation Mismatch.} OCD is inherently a streaming task, where early predictions may influence subsequent discovery. Existing protocols, however, typically report only the final accuracy after the entire stream has been processed, reducing online discovery to an endpoint clustering problem.
Models with similar final accuracy may behave very differently during inference. One may discover novel categories early and maintain stable identities, while another may repeatedly create redundant clusters, merge distinct categories, or recover only near the end. Endpoint-only evaluation therefore overlooks discovery timeliness, identity stability, and error accumulation.

\subsection{\textit{AAUC}: A Union-Based Online Evaluation Protocol}
\label{sec:aauc}

To address the above mismatches, we propose a union-based online evaluation protocol for OCD. Known-class outputs preserve the semantic identities established during training, whereas novel-class outputs remain permutation-invariant. The evaluation sets are constructed from the union of ground-truth membership and predicted routing, ensuring that known–novel boundary errors are explicitly penalized. We further evaluate every prefix of the test stream to capture performance throughout online discovery.

Let $\mathcal{Y}_{\mathrm{known}}$ denote the set of semantically defined classes available during training, $\mathcal{Y}_{\mathrm{novel}}$ denote the set of ground-truth novel classes appearing in the test stream, and $\hat{\mathcal{C}}_{\mathrm{novel}}$ denote the set of predicted novel clusters created online by the model. The prediction at time step $t$ therefore satisfies $\hat z_t\in\mathcal{Y}_{\mathrm{known}}\cup\hat{\mathcal{C}}_{\mathrm{novel}}$.

\paragraph{Identity-Preserving Evaluation of Known Classes.}
For known classes, we preserve the semantic identities established during offline training and prohibit post-hoc relabeling. Specifically, we define the known-class evaluation set as the union of samples that truly belong to known classes and samples that are predicted as known:
{\small
\begin{equation}
\Omega_{\mathrm{known}}
=
\{t:y_t\in\mathcal{Y}_{\mathrm{known}}\}
\cup
\{t:\hat z_t\in\mathcal{Y}_{\mathrm{known}}\}.
\end{equation}
}
The union-based known-class accuracy is defined as
{\small
\begin{equation}
A_{\mathrm{known}}^{\cup}
=
\frac{
\sum_{t\in\Omega_{\mathrm{known}}}
\mathbf{1}
\left[
y_t\in\mathcal{Y}_{\mathrm{known}}
\land
\hat z_t=y_t
\right]
}{
|\Omega_{\mathrm{known}}|
}.
\end{equation}
}
This metric directly measures the proportion of semantically correct predictions within the union set. Consequently, predicting a known sample as a novel cluster, confusing two known classes, and absorbing a novel sample into the known-class label space are all counted as errors and cannot be corrected through post-hoc label permutation.

\paragraph{Permutation-Invariant Evaluation of Novel Classes.}
For novel classes, the predicted clusters have no predefined semantic identities. Hungarian matching therefore remains appropriate, but it is restricted to the novel output space. We first define the union of ground-truth novel-class samples and samples predicted as novel clusters as
{\small
\begin{equation}
\Omega_{\mathrm{novel}}
=
\{t:y_t\in\mathcal{Y}_{\mathrm{novel}}\}
\cup
\{t:\hat z_t\in\hat{\mathcal{C}}_{\mathrm{novel}}\}.
\end{equation}
}
We then construct a contingency matrix between predicted novel clusters and ground-truth novel classes:
{\small
\begin{equation}
M_{c,k}^{\mathrm{novel}}
=
\#\{t:
\hat z_t=c,\,
y_t=k,\,
c\in\hat{\mathcal{C}}_{\mathrm{novel}},\,
k\in\mathcal{Y}_{\mathrm{novel}}\}.
\end{equation}
}
The Hungarian algorithm is used to obtain the optimal one-to-one mapping
$\pi_{\mathrm{novel}}^*
=
\arg\max_{\pi}
\sum_c
M_{c,\pi(c)}^{\mathrm{novel}}$.
The novel-class discovery performance is defined as
{\small
\begin{equation}
A_{\mathrm{novel}}^{\cup}
=
\frac{
\sum_c
M_{c,\pi_{\mathrm{novel}}^*(c)}^{\mathrm{novel}}
}{
|\Omega_{\mathrm{novel}}|
}.
\end{equation}
}
This design includes both novel-to-known missed discoveries and known-to-novel false discoveries in the denominator, preventing known--novel boundary errors from being hidden by ground-truth-only subset evaluation.

\newcommand{\TalonCifarHundredH}{7.0}
\newcommand{\TalonCifarHundredOld}{77.1}
\newcommand{\TalonCifarHundredNew}{3.7}
\begin{table*}[t]
\centering
\small
\setlength{\tabcolsep}{2.2pt}
\begin{tabular*}{\textwidth}{@{\extracolsep{\fill}}l*{5}{rrr@{\quad}}rrr@{}}
\toprule
Method (New / Orig.) & \multicolumn{3}{c}{\textbf{TALON} (1 / 1)} & \multicolumn{3}{c}{\textbf{LTC} (2 / 4)} & \multicolumn{3}{c}{\textbf{SynC} (3 / 3)} & \multicolumn{3}{c}{\textbf{AGE} (4 / 2)} & \multicolumn{3}{c}{\textbf{PHE} (5 / 5)} & \multicolumn{3}{c}{\textbf{SMILE} (6 / 6)} \\
\cmidrule(lr){2-4}\cmidrule(lr){5-7}\cmidrule(lr){8-10}\cmidrule(lr){11-13}\cmidrule(lr){14-16}\cmidrule(lr){17-19}
 & All & Old & New & All & Old & New & All & Old & New & All & Old & New & All & Old & New & All & Old & New \\
\midrule
CIFAR-10 & 26.2 & 81.1 & 15.7 & 20.3 & 41.0 & 13.5 & 37.7 & 41.4 & 35.0 & 16.0 & 38.7 & 10.1 & 9.8 & 35.7 & 5.8 & 1.3 & 48.1 & 0.7 \\
CIFAR-100 & \TalonCifarHundredH & \TalonCifarHundredOld & \TalonCifarHundredNew & 10.5 & 55.7 & 5.8 & 21.3 & 49.6 & 13.6 & 11.8 & 39.6 & 7.0 & 9.9 & 37.1 & 5.8 & 6.5 & 38.6 & 3.6 \\
ImageNet-100 & 23.1 & 86.8 & 13.3 & 28.2 & 54.7 & 19.0 & 21.8 & 64.4 & 13.1 & 12.1 & 53.7 & 6.8 & 9.3 & 40.9 & 5.3 & 4.8 & 57.1 & 2.5 \\
CUB-200-2011 & 27.0 & 41.9 & 19.9 & 20.2 & 36.8 & 14.0 & 12.0 & 14.2 & 10.4 & 16.4 & 25.5 & 12.2 & 13.4 & 22.0 & 9.7 & 7.5 & 24.4 & 4.5 \\
Stanford Cars & 24.7 & 44.9 & 17.1 & 19.6 & 40.0 & 13.0 & 5.7 & 7.2 & 4.7 & 12.9 & 17.0 & 10.4 & 11.5 & 17.2 & 8.7 & 5.8 & 11.8 & 3.8 \\
Oxford Pets & 44.5 & 66.2 & 33.5 & 35.1 & 64.6 & 24.2 & 25.6 & 60.9 & 16.2 & 25.4 & 40.1 & 18.7 & 27.5 & 49.5 & 19.1 & 2.7 & 58.5 & 1.4 \\
Food101 & 12.9 & 60.2 & 7.2 & 10.5 & 33.9 & 6.2 & 15.2 & 22.8 & 11.5 & 11.6 & 22.8 & 8.0 & 10.0 & 17.9 & 7.1 & 2.6 & 20.5 & 1.4 \\
\midrule
Mean / Avg. Rank & \multicolumn{3}{c}{23.6 / 2.00} & \multicolumn{3}{c}{20.6 / 2.43} & \multicolumn{3}{c}{19.9 / 3.00} & \multicolumn{3}{c}{15.2 / 3.43} & \multicolumn{3}{c}{13.1 / 4.29} & \multicolumn{3}{c}{4.5 / 5.86} \\
\bottomrule
\end{tabular*}
\caption{Three-seed means (\%) for \textit{AAUC-H} (All) and its Old and New components. Ranks beside each method (New / Orig.) reflect mean ranks across datasets under \textit{AAUC-H} and Strict-Hungarian, respectively.}
\label{tab:main-aauch}
\end{table*}

\paragraph{Prefix-Wise Online Performance.}
To measure dynamic performance over the complete test stream, we compute $A_{\mathrm{known}}^{(t)}$ and $A_{\mathrm{novel}}^{(t)}$ on every prefix $\mathcal{D}_{1:t}$ and define
{\small
\begin{equation}
\mathrm{\textit{AAUC}}_{\mathrm{\textit{old}}}
=
\frac{1}{T}
\sum_{t=1}^{T}
A_{\mathrm{known}}^{(t)},
\qquad
\mathrm{\textit{AAUC}}_{\mathrm{\textit{new}}}
=
\frac{1}{T}
\sum_{t=1}^{T}
A_{\mathrm{novel}}^{(t)},
\end{equation}
}
where $T$ denotes the total number of online inference steps. Unlike endpoint accuracy, these metrics evaluate the model throughout online inference. Delayed discovery, temporary instability, and performance degradation caused by accumulated errors all reduce the corresponding \textit{AAUC} score. Our primary metric, \textit{AAUC-H}, is the harmonic mean of the known- and novel-class components:
{\small
\begin{equation}
\mathrm{\textit{AAUC-H}}
=
\frac{
2\mathrm{\textit{AAUC}}_{\mathrm{\textit{old}}}\mathrm{\textit{AAUC}}_{\mathrm{\textit{new}}}
}{
\mathrm{\textit{AAUC}}_{\textit{old}}+\mathrm{\textit{AAUC}}_{\mathrm{\textit{new}}}
}.
\end{equation}
}
The harmonic mean emphasizes balanced performance between known-class preservation and novel-class discovery. Strong performance on one side cannot compensate for a systematic failure on the other. As a complementary metric, we report the sample-ratio-weighted average
{\small
\begin{equation}
\mathrm{\textit{AAUC-Avg}}
=
\frac{
N_{\mathrm{known}}\mathrm{\textit{AAUC}}_{\mathrm{\textit{old}}}
+
N_{\mathrm{\textit{novel}}}\mathrm{\textit{AAUC}}_{\mathrm{\textit{new}}}
}{
N_{\mathrm{known}}+N_{\mathrm{novel}}
},
\end{equation}
}
where $N_{\mathrm{known}}$ and $N_{\mathrm{novel}}$ denote the numbers of old and novel samples in the complete test stream. \textit{AAUC-Avg} more closely reflects sample-level aggregate performance, but is also more sensitive to class proportions and strong performance on only one side.

\subsection{\textit{BYD-NEV-OCD-2023}: A Temporally Auditable Benchmark}
\label{sec:byd_benchmark}

Beyond metric design, benchmark validity is another concern in category discovery. Recent methods increasingly rely on vision–language models such as CLIP, whose representations are learned from web-scale image–text data. Existing benchmarks may therefore overlap with pretraining corpora at the image, category, or semantic level \cite{GET, SynC, TLSA, AGCDLLM}. As a result, apparent discovery gains may partly reflect the recovery of pretrained knowledge rather than the identification of genuinely unseen categories \cite{uday2020large, carlini2021extracting, lee2022deduplicating}.

To reduce this risk, we construct \textit{BYD-NEV-OCD-2023}, a temporally auditable benchmark for fine-grained new-energy vehicle discovery. The dataset focuses on vehicle models publicly introduced after the release of widely used visual and vision–language backbones, reducing the likelihood of direct category-level overlap with their pretraining data.

\textit{BYD-NEV-OCD-2023} contains 24 fine-grained categories and 3,600 high-quality images selected from more than 13,000 candidates. The data are collected from multiple sources and processed through automatic quality filtering, irrelevant-content removal, near-duplicate detection, and multiple rounds of manual verification. Candidate categories are selected based on their public-release time, naming independence, visual distinguishability, and data availability.

We retain category release dates and source metadata to support auditing of category emergence and dataset construction. The benchmark also provides balanced class distributions, temporally controlled known–novel splits, and fixed stream orders for reproducible comparison under identical online sequences. The release dates let us compare the introduction of each vehicle model with the release of the pretrained backbone. This temporal criterion reduces the risk of direct category overlap. The extent of any residual overlap with undisclosed pretraining corpora remains unknown. Together with \textit{AAUC}, \textit{BYD-NEV-OCD-2023} provides a more reliable testbed for evaluating emerging-category discovery in online streams. \mbox{Figure~\ref{fig:byd-dataset}} (right) shows how we select vehicle categories and curate images for \mbox{\textit{BYD-NEV-OCD-2023}}.

\section{Experiments}

\paragraph{Datasets.}
We re-evaluate six representative OCD methods, including SMILE~\cite{SMILE}, PHE~\cite{PHE}, SynC~\cite{SynC}, AGE~\cite{AGE}, LTC~\cite{LTC}, and TALON~\cite{TALON}, on seven standard benchmarks. The coarse-grained datasets include CIFAR-10, CIFAR-100~\cite{cifar}, and ImageNet-100~\cite{2015imagenet}, while the fine-grained datasets include CUB-200-2011~\cite{CUB}, Stanford Cars~\cite{scars}, Oxford-IIIT Pets~\cite{pets}, and Food-101~\cite{food}. We additionally evaluate these methods on the proposed \textit{BYD-NEV-OCD-2023} benchmark.

\begin{table*}[t]
\centering
\small
\setlength{\tabcolsep}{2.2pt}
\begin{tabular*}{\textwidth}{@{\extracolsep{\fill}}l*{5}{rrr@{\quad}}rrr@{}}
\toprule
Method (New / Orig.) & \multicolumn{3}{c}{\textbf{TALON} (1 / 1)} & \multicolumn{3}{c}{\textbf{LTC} (2 / 4)} & \multicolumn{3}{c}{\textbf{SynC} (3 / 3)} & \multicolumn{3}{c}{\textbf{AGE} (4 / 2)} & \multicolumn{3}{c}{\textbf{PHE} (5 / 5)} & \multicolumn{3}{c}{\textbf{SMILE} (6 / 6)} \\
\cmidrule(lr){2-4}\cmidrule(lr){5-7}\cmidrule(lr){8-10}\cmidrule(lr){11-13}\cmidrule(lr){14-16}\cmidrule(lr){17-19}
 & All & Old & New & All & Old & New & All & Old & New & All & Old & New & All & Old & New & All & Old & New \\
\midrule
CIFAR-10 & 37.5 & 81.1 & 15.7 & 22.7 & 41.0 & 13.5 & 37.1 & 41.4 & 35.0 & 19.6 & 38.7 & 10.1 & 15.8 & 35.7 & 5.8 & 16.5 & 48.1 & 0.7 \\
CIFAR-100 & 52.6 & \TalonCifarHundredOld & \TalonCifarHundredNew & 39.1 & 55.7 & 5.8 & 37.6 & 49.6 & 13.6 & 28.7 & 39.6 & 7.0 & 26.7 & 37.1 & 5.8 & 26.9 & 38.6 & 3.6 \\
ImageNet-100 & 37.8 & 86.8 & 13.3 & 30.9 & 54.7 & 19.0 & 30.2 & 64.4 & 13.1 & 22.4 & 53.7 & 6.8 & 17.2 & 40.9 & 5.3 & 20.7 & 57.1 & 2.5 \\
CUB-200-2011 & 27.2 & 41.9 & 19.9 & 21.6 & 36.8 & 14.0 & 11.7 & 14.2 & 10.4 & 16.6 & 25.5 & 12.2 & 13.8 & 22.0 & 9.7 & 11.1 & 24.4 & 4.5 \\
Stanford Cars & 26.1 & 44.9 & 17.1 & 21.8 & 40.0 & 13.0 & 5.5 & 7.2 & 4.7 & 12.5 & 17.0 & 10.4 & 11.5 & 17.2 & 8.7 & 6.4 & 11.8 & 3.8 \\
Oxford Pets & 44.8 & 66.2 & 33.5 & 38.1 & 64.6 & 24.2 & 31.6 & 60.9 & 16.2 & 26.1 & 40.1 & 18.7 & 29.6 & 49.5 & 19.1 & 21.1 & 58.5 & 1.4 \\
Food101 & 25.1 & 60.2 & 7.2 & 15.6 & 33.9 & 6.2 & 15.3 & 22.8 & 11.5 & 13.0 & 22.8 & 8.0 & 10.7 & 17.9 & 7.1 & 7.9 & 20.5 & 1.4 \\
\midrule
Mean / Avg. Rank & \multicolumn{3}{c}{35.9 / 1.00} & \multicolumn{3}{c}{27.1 / 2.14} & \multicolumn{3}{c}{24.1 / 3.57} & \multicolumn{3}{c}{19.9 / 3.86} & \multicolumn{3}{c}{17.9 / 5.00} & \multicolumn{3}{c}{15.8 / 5.43} \\
\bottomrule
\end{tabular*}
\caption{\textit{AAUC-Avg} (\%). We compute All from the reported three-seed means for Old and New. The Old weights for all methods are $1/3$, $2/3$, $1/3$, $1/3$, $0.325$, $943/2738$, and $51/151$ in row order. We average before rounding.}
\label{tab:main-aaucavg}
\end{table*}

\paragraph{Implementation Details.} We use the best configuration reported in the original paper for each method and keep its hyperparameters fixed throughout the main comparison. Each method retains its original backbone, training procedure, and inference settings. Identical data partitions and test-stream orders are used across all evaluation protocols. This paired comparison isolates the effect of the evaluation rules on reported performance. Experiments are conducted on eight NVIDIA A800 GPUs with 80 GB memory each. Limited computational resources prevented an exhaustive hyperparameter search for each method. We will report the results of follow-up experiments, including the best settings found for each method under the proposed metrics, at \url{https://github.com/brandinzhang/OCD-Bench}.

\paragraph{Evaluation Protocols.}
We compare the conventional Strict-Hungarian and Greedy-Hungarian protocols with our union-based online evaluation. The proposed protocol computes \textit{AAUC-old} and \textit{AAUC-new} throughout the test stream, and their harmonic mean, \textit{AAUC-H}, serves as the primary metric because it penalizes failure in either known-class preservation or novel-class discovery. We also report \textit{AAUC-Avg}, a sample-ratio-weighted average of the two components based on the fixed ground-truth numbers of old and novel samples in the complete test split. All metrics are computed from the same per-sample predictions and data partitions.

\begin{figure*}[t]
\centering
\includegraphics[width=\textwidth]{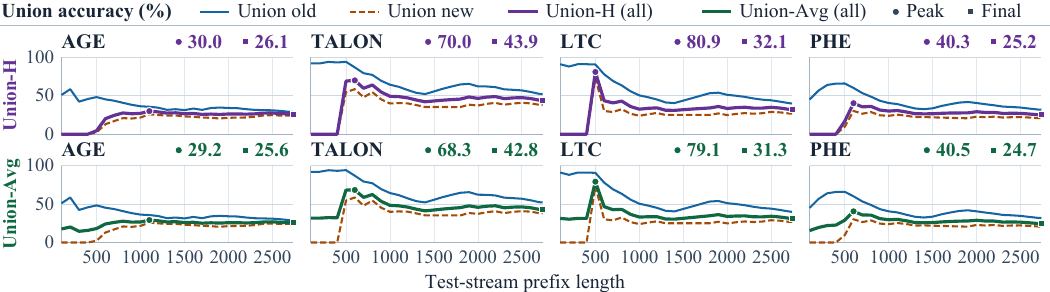}
\caption{Streaming performance can rise first and then degrade.
The top and bottom rows show \mbox{\textit{Union-H}} and \mbox{\textit{Union-Avg}}, respectively, computed at each test-stream prefix before temporal averaging.}
\label{fig:streaming-trajectories}
\end{figure*}

\subsection{Re-evaluating Existing OCD Methods}
\paragraph{Finding 1: Hungarian-style accuracy can conceal semantic distortions of known classes.}
Tables~\ref{tab:main-aauch} and~\ref{tab:main-aaucavg} report the re-evaluation results of six representative OCD methods on seven datasets. Changing the evaluation protocol substantially alters both the ranking of the methods and the types of errors the scores reveal. Under the original Strict-Hungarian protocol, AGE and TALON achieve similar average ranks, while TALON, LTC, and SynC rank highest under \textit{AAUC-H}. This difference indicates that the two protocols evaluate distinct properties. Strict-Hungarian mainly assesses whether the final predicted identifiers can be remapped post hoc to ground-truth classes, while our protocol evaluates whether the model makes correct known-class recognition and novel-class discovery decisions throughout the online stream.

Known classes have fixed semantic identities learned from labeled training data and should not be treated as anonymous clusters. Misclassifying a known sample as another known class or routing it to the novel-cluster space should therefore be counted directly as a recognition error. However, global Hungarian matching can absorb part of these errors, causing systems with substantially different online behavior to obtain similar final All accuracy.

\paragraph{\textbf{Takeaway 1: The union protocol tracks known-label preservation and novel-class discovery.}}
Our protocol resolves the above ambiguity by preserving known-class outputs in their fixed semantic label space and applying permutation-invariant matching only to anonymous novel clusters. It therefore distinguishes methods that genuinely preserve known-class semantics and discover novel categories from those that mainly benefit from \mbox{post-hoc relabeling}.

\textit{AAUC-Avg} and \textit{AAUC-H} yield the same overall ordering by mean rank, although rankings differ on individual datasets. TALON ranks first on all seven datasets under \textit{AAUC-Avg}. Since \textit{AAUC-Avg} weights the two components by the numbers of known and novel samples, strong performance on the larger or easier subset can dominate the final score. In contrast, \textit{AAUC-H} penalizes poor performance on either component. Thus, \textit{AAUC-Avg} reflects aggregate sample-level performance, whereas \textit{AAUC-H} emphasizes balanced known-class preservation and novel-class discovery.

\begin{table}[t]
\centering
\small
\setlength{\tabcolsep}{1.65pt}
\begin{tabular*}{\columnwidth}{@{\extracolsep{\fill}}lccccccccc@{}}
\toprule
\multirow{2}{*}{Method}
& \multicolumn{4}{c}{DINO}
& \multicolumn{4}{c}{CLIP}
& \multirow{2}{*}{$\Delta$Avg.} \\
\cmidrule(lr){2-5}\cmidrule(lr){6-9}
& CUB & SCars & Pets & Food
& CUB & SCars & Pets & Food
& \\
\midrule
TALON
& 29.5 & 25.7 & 46.8 & 12.0
& 28.4 & 35.1 & 51.4 & 32.3
& 8.3 \\
LTC
& 20.5 & 19.7 & 34.5 & 12.4
& 24.0 & 26.1 & 35.0 & 27.0
& 6.2 \\
\midrule
Overall
& 25.0 & 22.7 & 40.7 & 12.2
& 26.2 & 30.6 & 43.2 & 29.7
& 7.3 \\
\bottomrule
\end{tabular*}
\caption{CLIP gives a larger gain on common fine-grained benchmarks. $\Delta$Avg. denotes the average improvement of CLIP over DINO across the four datasets.}
\label{tab:clip-dino-finegrained}
\end{table}

\subsection{What Does Existing Evaluation Conceal?}

\begin{figure}[tb]
\centering
\includegraphics[width=\linewidth]{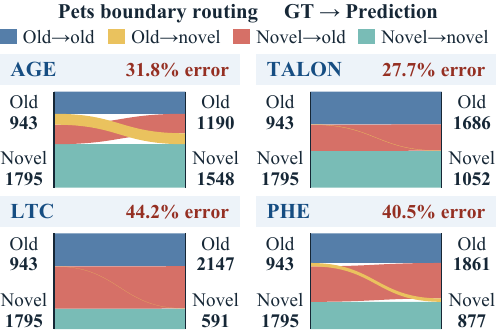}
\caption{Boundary routing exposes known--novel collapse. The flow visualization shows whether known samples remain in the known-class label space and whether novel samples are absorbed into known labels or correctly routed to novel clusters.}
\label{fig:boundary-routing}
\end{figure}

\paragraph{Finding 2: Known--novel boundary errors are a major failure mode concealed by existing evaluation.}
Figure~\ref{fig:boundary-routing} further visualizes this known--novel boundary collapse.

These results show that computing Hungarian accuracy separately on the known and novel subsets is insufficient for OCD evaluation. A model may produce separable feature clusters while still failing to determine whether a sample belongs to the fixed known-class space or should trigger novel-class discovery. Such routing errors directly alter the semantic meaning of predictions and are therefore more consequential than ordinary within-space classification errors.

\begin{table}[t]
\centering
\small
\setlength{\tabcolsep}{3.0pt}
\begin{tabular*}{\columnwidth}{@{\extracolsep{\fill}}lccc ccc c@{}}
\toprule
\multirow{2}{*}{Method}
& \multicolumn{3}{c}{DINO}
& \multicolumn{3}{c}{CLIP}
& \multirow{2}{*}{$\Delta$H} \\
\cmidrule(lr){2-4}\cmidrule(lr){5-7}
& H & Old & New
& H & Old & New
& \\
\midrule
TALON & 29.4 & 53.4 & 20.3 & 33.2 & 50.0 & 24.9 & 3.8 \\
LTC   & 23.1 & 48.3 & 15.2 & 28.4 & 49.2 & 20.0 & 5.3 \\
PHE   & 21.8 & 39.3 & 15.1 & 27.9 & 37.5 & 22.2 & 6.1 \\
AGE   & 8.1  & 14.1 & 5.7  & 12.3 & 22.6 & 8.5  & 4.2 \\
\midrule
Overall & 20.6 & 38.8 & 14.1 & 25.4 & 39.8 & 18.9 & 4.8 \\
\bottomrule
\end{tabular*}
\caption{CLIP improves \textit{AAUC-H} over DINO on \textit{BYD-NEV-OCD-2023} across all four methods. Values are \textit{AAUC} percentages; $\Delta$H is the \textit{AAUC-H} gain of CLIP over DINO.}
\label{tab:clip-dino-nev}
\end{table}

\paragraph{Finding 3: Strong old-class recognition can coexist with poor novel-class discovery.}
Old-class recognition and novel-class discovery reflect distinct capabilities. A method may preserve old-class accuracy while over-relying on existing decision boundaries and absorbing novel samples into the old-class space. Conversely, it may create numerous novel clusters but fail to maintain stable category identities because of fragmentation and routing errors. Old-class accuracy and final All accuracy can each obscure this imbalance. As shown in Table~\ref{tab:main-aauch}, TALON achieves an \mbox{\textit{AAUC-old}} of $\TalonCifarHundredOld$ on CIFAR-100 but only $\TalonCifarHundredNew$ \textit{AAUC-new}, resulting in an \textit{AAUC-H} of $\TalonCifarHundredH$. The large gap between the two components explains why the harmonic mean remains low despite strong recognition of known classes.

\paragraph{\textbf{Finding 4: Streaming performance often improves initially but degrades as online errors accumulate.}}
The step-wise trajectories show that many methods improve early in the stream, when only a small number of relatively clean novel prototypes must be maintained and incoming samples help refine the emerging category structure. As more samples arrive, however, routing errors, fragmented clusters, and contaminated prototypes accumulate, leading to performance degradation. Figure~\ref{fig:streaming-trajectories} illustrates this non-monotonic behavior. For SMILE, the Open-K statistics reveal substantial category proliferation, producing $242$ predicted novel identities for $100$ ground-truth classes on CUB and $124$ identities for $50$ classes on Food101. In contrast, TALON remains more stable throughout the stream, consistent with its test-time adaptation of the encoder and prototype memory. These results highlight prototype correction, error suppression, and long-term adaptation stability as important directions for~OCD~methods.

\subsection{Discussion of Existing OCD Methods}

\paragraph{Takeaway 2: Potential pretraining overlap may amplify CLIP's advantage on classical benchmarks without invalidating prior conclusions.}
To examine whether CLIP's advantage on established benchmarks partly stems from semantic pretraining or data overlap, we compare DINO~\cite{Caron_2021_ICCV} and CLIP on the newly constructed \textit{BYD-NEV-OCD-2023} benchmark. As shown in Tables~\ref{tab:clip-dino-finegrained} and~\ref{tab:clip-dino-nev}, CLIP generally yields larger gains on conventional fine-grained benchmarks. On \textit{BYD-NEV-OCD-2023}, however, it improves the mean \textit{AAUC-H} of TALON, LTC, PHE, and AGE by $4.8$ points, representing a smaller but consistent gain.

CLIP shows a smaller advantage on \textit{BYD-NEV-OCD-2023} than on classical benchmarks. This supports the concern that pretraining overlap may inflate performance on established datasets, but does not suggest that all CLIP gains result from data leakage. Even for categories introduced after commonly used pretrained backbones, language-supervised pretraining remains beneficial. A more balanced interpretation is that potential overlap affects the magnitude of the gain, while language supervision itself provides more transferable visual-semantic representations.

\paragraph{Takeaway 3: Language priors and known-class debiasing provide complementary routes to novel-class discovery.}
From the perspective of novel-class discovery, LTC and SynC are competitive on multiple datasets, but they follow different mechanisms. LTC starts from the visual modality and uses adversarial learning to reduce overfitting to old-class decision boundaries, thereby preserving more representation space for novel samples. SynC uses language priors to improve the visual-semantic structure, allowing novel samples to obtain more transferable representations.

These results suggest two complementary directions for improving novel-class discovery. One is to suppress representation bias induced by known-class supervision, while the other is to incorporate external semantic priors for more transferable open-category representations. Their combination motivates future research on language-guided representation learning, adversarial known-class debiasing, and their integration with online prototype adaptation.

\section{Conclusion}

We revisit the evaluation of On-the-Fly Category Discovery and show that Hungarian-style protocols can obscure known--novel boundary errors, while endpoint-only metrics fail to capture online dynamics. To address these limitations, we propose a union-based online evaluation protocol that preserves predefined known-class identities, applies permutation-invariant matching only to novel clusters, and summarizes stream-wise performance using \textit{AAUC-H}. Re-evaluating representative methods across multiple benchmarks reveals substantial ranking changes and exposes previously overlooked failure modes. We further introduce \textit{BYD-NEV-OCD-2023}, a temporally auditable fine-grained benchmark designed to reduce direct overlap with pretraining data.

\section*{Acknowledgments}
\phantomsection
\addcontentsline{toc}{section}{Acknowledgments}

This work was supported in part by the Young Scientists Fund of the National Natural Science Foundation of China under Grant 62606528, in part by the Open Research Fund of the State Key Laboratory of Multimodal Artificial Intelligence Systems, Institute of Automation, Chinese Academy of Sciences, under Grant MAIS2026035, and in part by the Fundamental Research Funds for China Agricultural University under Grant 2026TC098. We thank the National Innovation Center for Digital Fishery and the Key Laboratory of Agricultural Informatization Standardization.

\FloatBarrier
\phantomsection
\addcontentsline{toc}{section}{References}
\bibliographystyle{aaai2027}
\bibliography{aaai27-crc}

\end{document}